%% file: Submission2027.tex
\documentclass[letterpaper]{article} % DO NOT CHANGE THIS
\usepackage{aaai2027}  % DO NOT CHANGE THIS
\usepackage[hyphens]{url}  % DO NOT CHANGE THIS
\usepackage{graphicx} % DO NOT CHANGE THIS
\usepackage{natbib}  % DO NOT CHANGE THIS AND DO NOT ADD ANY OPTIONS TO IT
\usepackage{caption} % DO NOT CHANGE THIS AND DO NOT ADD ANY OPTIONS TO IT
\usepackage{algorithm}
\usepackage{algorithmic}
\usepackage{subcaption}

\usepackage{newfloat}
\usepackage{listings}
\DeclareCaptionStyle{ruled}{labelfont=normalfont,labelsep=colon,strut=off} % DO NOT CHANGE THIS
\floatstyle{ruled}
\newfloat{listing}{tb}{lst}{}
\floatname{listing}{Listing}

\usepackage{booktabs}

\usepackage{multirow}
\usepackage{makecell}
\usepackage{amsmath}
\usepackage{amssymb}

\title{CEDA: Cross-Exit Disentanglement and Prototype Anchoring for Unsupervised Cross-Domain Euphemism Detection}

\author{
    Mengxuan Li\textsuperscript{\rm 1}\equalcontrib,
    Jie Sun\textsuperscript{\rm 1}\equalcontrib,
    Qiyi He\textsuperscript{\rm 1,2},
    Dingfeng Song\textsuperscript{\rm 1},
    Sibei Chen\textsuperscript{\rm 1},
    Yuxue Hu\textsuperscript{\rm 1,2}\thanks{Corresponding authors.},
    Zhiwei Ye\textsuperscript{\rm 1,2}\footnotemark[2]
}

\affiliations{
    \textsuperscript{\rm 1}School of Computer Science and Artificial Intelligence,
    Hubei University of Technology, Wuhan 430000, Hubei, China\\
    \textsuperscript{\rm 2}Hubei Provincial Key Laboratory of Green Intelligent Computing Power Network,\\
    Hubei University of Technology, Wuhan 430000, Hubei, China\\
    \{102411245, sunjie, qiyi.he, 102413010, 2411641102, hyxue, hgcsyzw\}@hbut.edu.cn
}

\begin{document}

\maketitle

\begin{abstract}
Euphemism detection aims to determine whether an expression is used euphemistically in context and is fundamental to content moderation. However, euphemisms evolve rapidly across topics and communities, making annotation for new domains costly and causing supervised models to degrade significantly under cross-domain transfer. Unsupervised cross-domain euphemism detection thus becomes essential, yet faces two key challenges. First, source-domain lexical shortcuts are entangled with transferable contextual-pragmatic cues; holistic alignment can thus preserve spurious correlations or discard euphemism-discriminative information. Second, without target-domain labels, class-level alignment relies on noisy pseudo-labels, which can distort the target semantic structure. To this end, we propose CEDA, an unsupervised cross-domain euphemism detection framework comprising two core modules. The cross-exit consensus residual decoupling module separates transferable semantics from domain-specific lexical information, suppressing erroneous transfer of source lexical shortcuts. The cross-exit prototype class anchoring module aligns target samples using source-domain class prototypes and reliability-weighted cross-exit soft consensus, thereby reducing pseudo-label noise and preserving class structures. Experiments on 56 directed transfer tasks across eight domains show that CEDA achieves 69.73\% average accuracy, outperforming the strongest baseline by 5.08 percentage points. Ablation studies and representation analyses further validate the effectiveness of CEDA.
\end{abstract}

\noindent\textbf{Code} --- \url{https://github.com/DHZ68/CEDA} \\

\section{Introduction}
Euphemisms replace explicit, sensitive, offensive, or socially risky
expressions with more indirect and context-dependent alternatives~\cite{9519422}. They are widely used in online communities and social media to soften expression, conceal sensitive intent, or evade moderation~\cite{10.1145/3690624.3709183}. Automatically detecting euphemistic usage is therefore important for content moderation and online safety~\cite{hartvigsen-etal-2022-toxigen}. Since the same expression may be literal in one context but euphemistic in another, effective detection requires contextual and pragmatic understanding rather than reliance on surface lexical forms~\cite{sap-etal-2020-social}.

Euphemistic expressions continuously evolve across topics, communities, and platforms~\cite{lucy-bamman-2021-characterizing}. Different domains often develop distinct slang and coded expressions while sharing pragmatic mechanisms such as indirect reference and contextual reinterpretation~\cite{sun-xu-2022-tracing}. This lexical-pragmatic domain shift causes source-trained detectors to rely on domain-specific lexical patterns and degrade on unlabeled domains. Since repeatedly annotating emerging domains is costly while unlabeled target data are often abundant~\cite{gururangan-etal-2020-dont}, we investigate unsupervised cross-domain euphemism detection across distinct semantic categories within a shared corpus.

\begin{figure}[!t]
    \centering
    \includegraphics[width=0.48\textwidth]{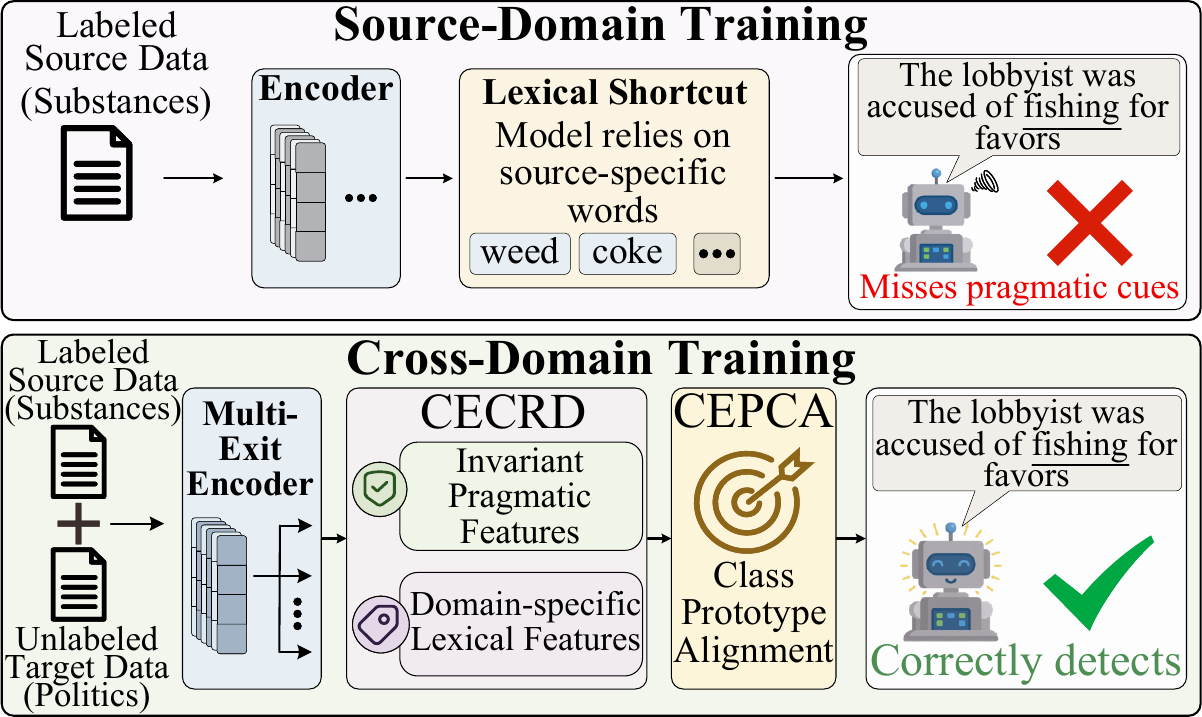}
    \caption{Motivation of CEDA for cross-domain euphemism detection.}
    \label{fig:motivation}
\end{figure}

Despite advances in euphemism detection and unsupervised cross-domain learning, two challenges remain~\cite{pmlr-v37-long15}. First, source-domain detectors may rely on domain-specific slang and topical words. These lexical shortcuts are entangled with transferable contextual-pragmatic cues, causing holistic alignment to preserve spurious correlations or suppress discriminative information~\cite{3780338.3782000}. Moreover, domain-level alignment alone provides limited guidance for disentangling these cues. Second, without target-domain annotations, class-level alignment relies on potentially unreliable pseudo-labels that may distort target class structures~\cite{zhu-etal-2025-large}. Conventional prototype alignment may also overlook cross-depth prediction inconsistencies, even for highly confident predictions. Effective adaptation therefore requires lexical-pragmatic disentanglement and reliable class-level alignment~\cite{9578759}.

As illustrated in Figure~\ref{fig:motivation}, we propose CEDA, an unsupervised cross-domain euphemism detection framework comprising two complementary modules. Cross-exit consensus residual decoupling (CECRD) separates transferable contextual-pragmatic semantics from domain-specific lexical information through agreement-guided disentanglement, thereby suppressing the transfer of source-domain lexical shortcuts. Cross-exit prototype class anchoring (CEPCA) aligns unlabeled target samples with source class prototypes through reliability-weighted cross-exit soft consensus, mitigating unreliable supervision and preserving target class structures without hard pseudo-labels.

Our contributions are as follows:

\begin{itemize}
\item We propose CEDA, a framework that adapts transferable euphemistic mechanisms across domains by explicitly separating contextual-pragmatic semantics from domain-specific lexical information, thereby suppressing the transfer of source-domain lexical shortcuts.

\item We introduce CECRD for cross-exit agreement-guided residual disentanglement, while CEPCA combines prediction confidence and cross-exit consistency for reliability-weighted soft semantic prototype anchoring without hard pseudo-labels.

\item Experiments on 56 directed transfer tasks across eight euphemism domains show that CEDA achieves superior target-domain generalization over existing euphemism detection and cross-domain adaptation baselines under diverse lexical-pragmatic shifts.
\end{itemize}

\begin{figure*}[!t]
    \centering
    \includegraphics[width=\textwidth]{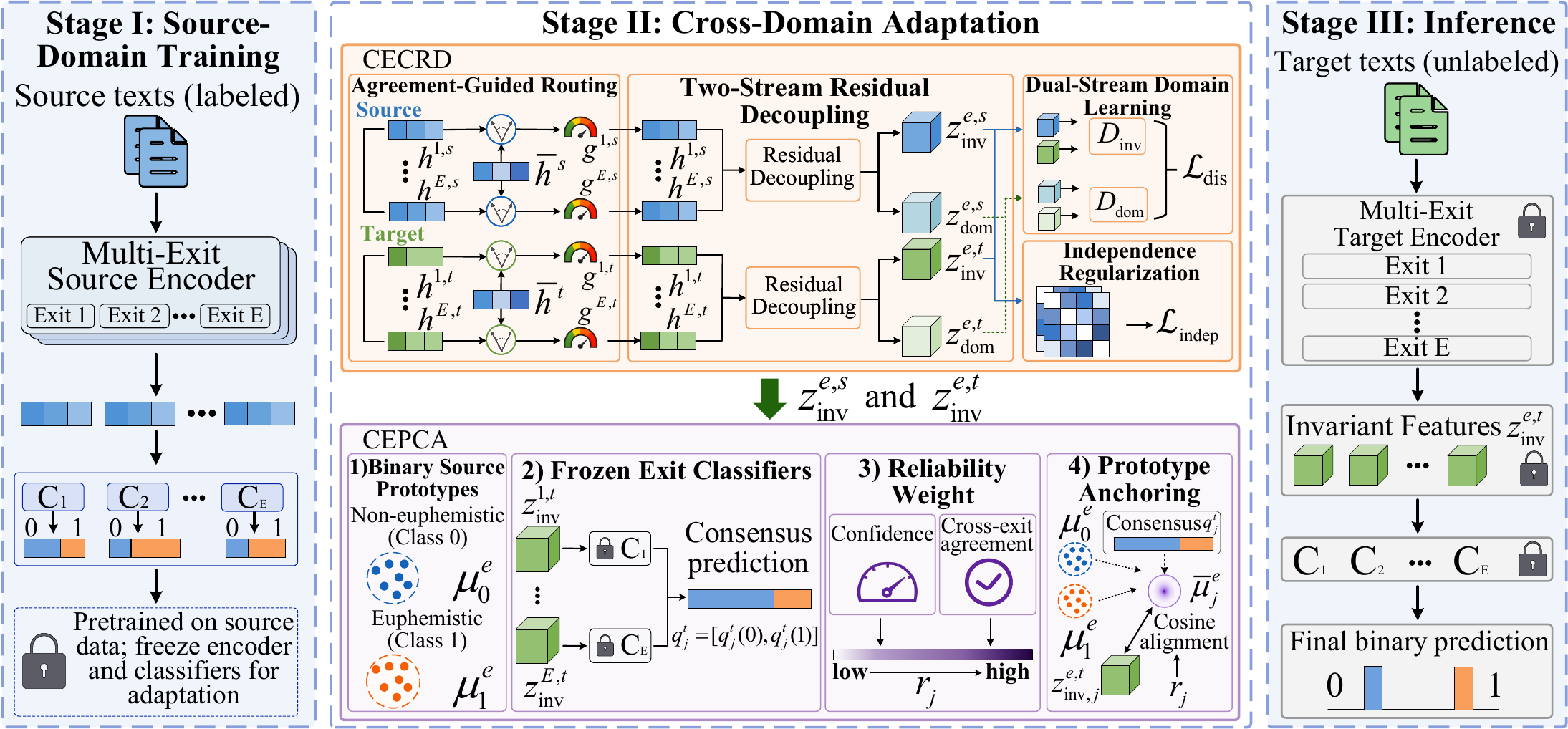}
    \caption{Overview of CEDA, including source-domain training, CECRD-based cross-domain adaptation, CEPCA-based prototype anchoring, and target-domain inference.}
    \label{fig:framework}
\end{figure*}
\section{Related Work}
Research on euphemism detection has mainly used lexical, distributional, and contextual evidence to identify indirect or coded expressions~\cite{zhu-bhat-2021-euphemistic-phrase}. Pretrained language models further improve the distinction between literal and euphemistic usages through contextual modeling~\cite{lee-etal-2023-feed}. Recent studies have explored bilingual euphemism detection and identification, unified generative modeling, and comparisons with large language models~\cite{hu-etal-2024-unified}. Feature alignment has also been used to bridge the text-text domain gap between automatically constructed training data and euphemism test data, but this setting differs from transfer across sensitive-topic domains~\cite{Hu2024}.

Unsupervised cross-domain learning transfers knowledge from a labeled source domain to an unlabeled target domain. Existing methods mainly reduce domain discrepancy through distribution matching or adversarial alignment~\cite{11445684}. Cross-domain text classification additionally incorporates target-domain language modeling and task-specific adaptation objectives~\cite{karouzos2021udalm}. TACIT employs teacher-guided variational feature disentanglement~\cite{song2024tacit}, while DADEE performs multi-level adversarial adaptation and knowledge distillation for early exiting~\cite{bajpai-hanawal-2024-dadee}. Unlike these methods, CEDA exploits cross-exit agreement to jointly guide invariant residual correction and domain-specific consensus subtraction before alignment.

Prototype-based adaptation methods such as TPN~\cite{8954306} and ProDA~\cite{9578759} exploit class prototypes for cross-domain alignment and pseudo-label refinement, respectively. DaMSTF~\cite{lu-etal-2023-damstf} employs meta-learning for pseudo-instance weighting, while ProtoS2~\cite{yang-etal-2023-prototype} selects reliable pseudo-labeled samples through prototype centrality. In contrast, CEPCA constructs soft semantic anchors and incorporates cross-exit agreement into reliability estimation, allowing samples with identical prediction confidence and semantic anchors to receive different alignment weights according to their cross-depth consistency.

Existing euphemism detection methods mainly focus on in-domain, supervised, or cross-lingual settings, leaving cross-exit agreement for lexical-pragmatic disentanglement and reliable class-level alignment insufficiently explored.

\section{Method}
\subsection{Problem Definition}
This work focuses on unsupervised cross-domain euphemism detection under the transductive unsupervised domain adaptation (UDA) setting. Let $\mathcal{D}_s=\{(x_i^s,y_i^s)\}_{i=1}^{N_s}$ denote a labeled source domain and $\mathcal{D}_t=\{x_j^t\}_{j=1}^{N_t}$ denote an unlabeled target domain, where $x$ denotes a context containing a potentially euphemistic term (PET), and $y\in\mathcal{Y}=\{0,1\}$ indicates whether the PET is used literally or euphemistically. The source and target domains share the same label space $\mathcal{Y}$ but differ in lexical realizations, topical contexts, and community-specific conventions, resulting in a lexical-pragmatic domain shift. The goal is to learn a detector that predicts target-domain labels without accessing them during training. Unlabeled target texts are accessible during adaptation, and evaluation is conducted on the entire target domain.

\subsection{Overall Architecture}
As shown in Figure~\ref{fig:framework}, CEDA consists of source pretraining, cross-domain adaptation, and inference. A BERT encoder with one exit at each of its 12 Transformer layers is pretrained on labeled source data with exit-specific classifiers. During adaptation, the target encoder initialized from the source encoder is jointly optimized with CECRD and domain discriminators, while the source encoder and task classifiers remain frozen. CECRD disentangles multi-depth representations, and CEPCA aligns invariant features with source prototypes through reliable cross-exit consensus. Inference uses only invariant features for depth-weighted prediction.

\subsection{Cross-Exit Consensus Residual Decoupling}
CECRD decomposes multi-depth representations into domain-invariant and domain-specific streams through agreement-guided residual decoupling. During adaptation, both source and target samples are processed by the trainable multi-exit encoder $F^t$, initialized from the frozen source encoder. For a sample $x_i^d$ from domain $d\in\{s,t\}$, the encoder computes multi-exit representations and their consensus:
\begin{equation}
h_i^{e,d}=F_e^t(x_i^d),
\qquad
\bar{h}_i^d=\frac{1}{E}\sum_{e=1}^{E}h_i^{e,d},
\end{equation}
where $F_e^t(\cdot)$ denotes the output of $F^t$ at the $e$-th exit, and $E=12$ is the total number of exits. The consensus representation $\bar h_i^d$ summarizes semantic information shared across different depths and provides a stable reference for subsequent decoupling.

CECRD measures the agreement between each exit and the cross-exit consensus, and combines it with a learnable routing score:
\begin{equation}
\begin{aligned}
a_i^{e,d}
&=
\frac{1}{2}
\Bigl[
1+
\operatorname{sim}_{\cos} \bigl(
\operatorname{Norm}(h_i^{e,d}),
\operatorname{Norm}(\bar{h}_i^d)
\bigr)
\Bigr],
\\
g_i^{e,d}
&=
\frac{1}{2}
\Bigl[
\sigma \bigl(
M_g^e(h_i^{e,d})
\bigr)
+
a_i^{e,d}
\Bigr],
\end{aligned}
\end{equation}
where $\mathrm{Norm}(\cdot)$ denotes $\ell_2$ normalization, $M_g^e(\cdot)$ is a gating MLP, $\sigma(\cdot)$ denotes the sigmoid function, and $\mathrm{sim}_{\cos}(\cdot,\cdot)$ denotes cosine similarity.

Based on the routing gate, CECRD decomposes each exit representation into an invariant stream and a domain-specific stream:
\begin{equation}
\begin{aligned}
z_{\mathrm{inv},i}^{e,d}
&=
h_i^{e,d}
+
g_i^{e,d}
\tanh\left(M_{\mathrm{inv}}^e(h_i^{e,d})\right),\\
z_{\mathrm{dom},i}^{e,d}
&=
M_{\mathrm{dom}}^e
\left(
h_i^{e,d}
-
g_i^{e,d}\bar h_i^d
\right),
\end{aligned}
\end{equation}
where $M_{\mathrm{inv}}^e(\cdot)$ and $M_{\mathrm{dom}}^e(\cdot)$ are the invariant residual MLP and domain projection MLP, respectively. The invariant stream preserves transferable contextual-pragmatic information, whereas the domain-specific stream captures lexical and topical variations.

To optimize the two streams, CECRD jointly uses a labeled source mini-batch $\{(x_i^s,y_i^s)\}_{i=1}^{B_s}$ and an unlabeled target mini-batch $\{x_j^t\}_{j=1}^{B_t}$. At exit $e$, source and target features are concatenated as $Z_{\mathrm{inv}}^e=[Z_{\mathrm{inv}}^{e,s}; Z_{\mathrm{inv}}^{e,t}]$ and $Z_{\mathrm{dom}}^e=[Z_{\mathrm{dom}}^{e,s}; Z_{\mathrm{dom}}^{e,t}]$. The binary domain labels are denoted by
$d$, with source and target samples assigned $0$ and $1$,
respectively. The dual-stream domain loss is
\begin{equation}
\begin{aligned}
\mathcal{L}_{\mathrm{dis}}
=
\frac{1}{2E}\sum_{e=1}^{E}
\Big[
&
\mathrm{CE} \left(
D_{\mathrm{inv}}^e \left(
\mathrm{GRL}_{\eta}(Z_{\mathrm{inv}}^e)
\right),
d
\right)
\\
+
&
\mathrm{CE} \left(
D_{\mathrm{dom}}^e(Z_{\mathrm{dom}}^e),
d
\right)
\Big],
\end{aligned}
\end{equation}
where $D_{\mathrm{inv}}^e(\cdot)$ and $D_{\mathrm{dom}}^e(\cdot)$ are binary domain classifiers, and $\mathrm{GRL}_{\eta}(\cdot)$ denotes the gradient reversal layer that reverses the gradient from the invariant domain classifier during backpropagation. Through gradient reversal, the invariant stream is encouraged to suppress domain information, whereas the domain-specific stream retains source-target lexical and topical variations.

Adversarial domain learning encourages the invariant features to confuse the domain discriminator, but residual domain information may still remain. We therefore introduce a domain-independence regularization based on the Hilbert-Schmidt Independence Criterion (HSIC)~\cite{10.1007/11564089_7}:
\begin{equation}
\mathcal{L}_{\mathrm{indep}}
=
\frac{1}{E}
\sum_{e=1}^{E}
\frac{
\operatorname{tr}
\left(
K_{\mathrm{inv}}^e H K_{d} H
\right)
}{
(B-1)^2
},
\end{equation}
where $B=B_s+B_t$ is the total number of source and target samples in the mini-batch. $K_{\mathrm{inv}}^e\in\mathbb{R}^{B\times B}$ is the RBF kernel matrix of $\ell_2$-normalized invariant features at exit $e$, with the squared bandwidth set to the detached median of nonzero pairwise squared distances. Similarly, $K_{d}\in\mathbb{R}^{B\times B}$ is the kernel matrix constructed from the binary domain labels $\mathbf d$ with $(K_d)_{mn}=\mathbb{I}(d_m=d_n)$. $H=I_B-\frac{1}{B}\mathbf{1}\mathbf{1}^{\top}$ is the centering matrix, and $\operatorname{tr}(\cdot)$ denotes the matrix trace. Both adversarial learning and HSIC regularization operate on the full invariant representation to suppress domain information. The overall CECRD objective is formulated as:

\begin{equation}
\mathcal{L}_{\mathrm{CECRD}}
=
\mathcal{L}_{\mathrm{dis}}
+
\lambda_{\mathrm{indep}}
\mathcal{L}_{\mathrm{indep}}.
\end{equation}

\subsection{Cross-Exit Prototype Class Anchoring}
CEPCA aligns target invariant features with source class prototypes through cross-exit soft consensus. Given a labeled source mini-batch $\{(x_i^s,y_i^s)\}_{i=1}^{B_s}$, the prototype of class $c$ at exit $e$ is computed as:
\begin{equation}
\mu_c^e
=
\operatorname{Norm} \Biggl(
\frac{1}{N_c^s}
\sum_{\substack{1\leq i\leq B_s\\ y_i^s=c}}
\operatorname{Norm} \bigl(
z_{\mathrm{inv},i}^{e,s}
\bigr)
\Biggr),
\end{equation}
where $B_s$ is the source mini-batch size and $N_c^s$ denotes the number of class-$c$ samples. If $N_c^s=0$, the normalized class-$c$ weight vector $\mathbf{w}_c^e$ of the frozen source classifier serves as the fallback prototype.

For an unlabeled target sample $x_j^t$, CEPCA feeds its invariant feature at each exit into the corresponding fixed source-trained classifier:
\begin{equation}
p_j^{e,t}
=
\mathrm{softmax}
\left(
C_e
\left(
z_{\mathrm{inv},j}^{e,t}
\right)
\right),
\end{equation}
where $C_e(\cdot)$ denotes the classifier at the $e$-th exit. CEPCA then aggregates the multi-exit predictions into a soft consensus distribution:
\begin{equation}
q_j^t
=
\sum_{e=1}^{E}
\alpha_e p_j^{e,t},
\qquad
\alpha_e
=
\frac{2e}{E(E+1)}.
\end{equation}

The depth-dependent weights assign greater importance to deeper exits while retaining complementary information from shallower exits.

Based on the consensus distribution, CEPCA constructs an exit-specific soft semantic anchor for each target sample:
\begin{equation}
\bar{\mu}_j^e
=
\operatorname{Norm} \Bigl(
\sum_{c\in\mathcal{Y}}
q_{j,c}^t\mu_c^e
\Bigr),
\end{equation}
where $q_{j,c}^t$ is the consensus probability of assigning target sample $x_j^t$ to class $c$. This soft anchor avoids forcing an unlabeled target sample to match a single potentially incorrect prototype.

To suppress unreliable target predictions, CEPCA assigns each target sample a reliability weight. We define its prediction confidence as
$\gamma_j=\max_{c\in\mathcal{Y}}q_{j,c}^t$ and measure cross-exit agreement by:
\begin{equation}
\rho_j
=
1-
\frac{1}{E|\mathcal{Y}|}
\sum_{e=1}^{E}
\left\|
p_j^{e,t}
-
q_j^t
\right\|_1 .
\end{equation}

The final reliability weight is computed as:
\begin{equation}
r_j
=
\frac{
\gamma_j^2\rho_j
}
{
\frac{1}{B_t}
\sum_{k=1}^{B_t}
\gamma_k^2\rho_k
+
\epsilon
},
\end{equation}
where $\epsilon$ is a small constant for numerical stability.

Finally, CEPCA minimizes the reliability-weighted cosine distance between target invariant features and their corresponding soft semantic anchors:
\begin{equation}
\mathcal{L}_{\mathrm{proto}}
=
\frac{1}{EB_t}
\sum_{e=1}^{E}
\sum_{j=1}^{B_t}
r_j
\Bigl[
1-\operatorname{sim}_{\cos} \bigl(
\operatorname{Norm}(z_{\mathrm{inv},j}^{e,t}),
\bar{\mu}_j^e
\bigr)
\Bigr].
\end{equation}

\subsection{Optimization Objective}
CEDA is optimized in two stages. In the source pretraining stage (Stage I), the multi-exit encoder and exit-specific task classifiers are trained on labeled source-domain data:
\begin{equation}
\mathcal{L}_{pre}
=
\frac{1}{E B_s}
\sum_{e=1}^{E}
\sum_{i=1}^{B_s}
\mathrm{CE}
\left(
C_e
\left(
F_e^s(x_i^s)
\right),
y_i^s
\right).
\end{equation}

In the unsupervised adaptation stage (Stage II), the pretrained source encoder $F^s$ and source-trained task classifiers $\{C_e\}_{e=1}^{E}$ are frozen. A target encoder $F^t$, initialized from $F^s$, is optimized jointly with CECRD and the domain discriminators using labeled source data and unlabeled target data. The source classification loss in the invariant feature space is defined as:

\begin{equation}
\mathcal{L}_{\mathrm{task}}
=
\frac{1}{EB_s}
\sum_{e=1}^{E}
\sum_{i=1}^{B_s}
\mathrm{CE}
\left(
C_e\left(z_{\mathrm{inv},i}^{e,s}\right),
y_i^s
\right).
\end{equation}

The overall adaptation objective is
\begin{equation}
\mathcal{L}_{\mathrm{adapt}}
=
\mathcal{L}_{\mathrm{task}}
+
\lambda_{1}\mathcal{L}_{\mathrm{CECRD}}
+
\lambda_{2}\mathcal{L}_{\mathrm{proto}}.
\end{equation}

The learnable loss weights $\lambda_1$, $\lambda_2$, and $\lambda_{\mathrm{indep}}$ are initialized to 0.5 and optimized without target-domain labels.

During inference (Stage III), only invariant features from all exits are classified by their corresponding frozen source classifiers, and the final prediction is determined by their depth-weighted probability consensus.

\section{Experiments}
\begin{table*}[!t]
\centering
\setlength{\tabcolsep}{2pt}
\resizebox{\textwidth}{!}{
\begin{tabular}{lccccccccccc}
\toprule
$S\to T$
& BERT & DAAT & DACL & IATN & TACIT & UDAPTER & UDALM & SimProF & GenPromptCL & DADEE & CEDA \\
\midrule
BF$\to$DE
& 57.62/61.82 & 53.86/61.26 & 58.46/61.43 & 51.57/60.27 & 58.25/61.69 & 52.40/43.84 & 58.66/62.07 & 54.70/57.53 & 56.37/58.61 & 56.99/56.54 & \textbf{59.50}/\textbf{62.11} \\

BF$\to$EM 
& 57.44/63.99 & 55.58/59.96 & 56.61/63.29 & 53.51/63.65 & 52.48/45.76 & 52.07/46.05 & \textbf{59.92}/\textbf{66.06} & 56.82/58.28 & 58.68/62.55 & 54.96/53.62 & 58.26/64.06 \\

BF$\to$PH 
& 63.76/68.48 & 60.44/63.79 & 61.33/60.05 & 61.72/68.89 & 62.87/69.41 & 55.57/56.79 & 63.89/65.30 & 62.48/64.91 & 64.53/68.25 & 59.92/61.21 & \textbf{65.04}/\textbf{69.97} \\

BF$\to$PO 
& 65.52/70.66 & 65.71/70.80 & 62.29/64.39& 48.38/48.96 & 65.33/68.18 & 41.90/31.77 & 64.00/66.67 & 61.14/65.31 & 63.81/68.95 & 64.76/67.60 & \textbf{67.62}/\textbf{71.38} \\

BF$\to$SE
& 60.00/64.38 & 60.89/62.67 & 63.56/64.38 & 47.56/56.93 & 60.44/49.72 & 57.78/57.01 & 66.67/64.35 & 59.11/61.98 & 62.22/64.72 & 65.78/60.91 & \textbf{67.56}/\textbf{65.07} \\

BF$\to$SU
& 59.67/62.52 & 57.25/68.14 & 62.64/68.25 & 53.16/57.29 & 63.57/66.67 & 57.43/62.88 & 59.85/64.24 & 60.97/66.88 & 62.64/70.22 & 54.46/57.24 & \textbf{66.36}/\textbf{71.13} \\

BF$\to$WE
& 50.12/44.19 & 38.87/22.07 & 47.84/32.28 & 41.70/33.42 & 43.51/19.14 & 45.16/28.07 & 39.42/13.29 & 65.54/67.58 & 35.64/11.47 & 43.43/21.76 & \textbf{66.01}/\textbf{68.09} \\

\midrule

DE$\to$BF
& 62.68/64.22 & 48.33/63.27 & 52.15/58.33 & 48.80/54.47 & 54.55/61.54 & 63.64/58.24 & 65.07/62.56 & 59.81/58.00 & 51.67/46.56 & 68.42/61.27 & \textbf{69.38}/\textbf{64.84} \\

DE$\to$EM
& 62.60/70.38 & 60.74/69.45 & 61.36/68.25 & 54.75/66.77 & 60.54/65.46 & 57.44/60.38 & 59.09/62.78 & 57.85/60.92 & 63.43/70.30 & 64.46/69.50 & \textbf{64.88}/\textbf{70.89} \\

DE$\to$PH
& 67.99/71.28 & 53.65/48.58 & 63.25/70.01 & 58.64/70.06 & 68.12/70.66 & 58.77/61.76 & 61.84/65.19 & 64.15/68.54 & 66.71/71.33 & 65.30/70.83 & \textbf{69.91}/\textbf{71.92} \\

DE$\to$PO
& 65.71/71.88 & 60.19/62.61 & 64.76/67.94 & 48.19/54.05 & 67.24/71.24 & 57.71/61.72 & 64.76/69.92 & 68.38/73.57 & 69.33/71.29 & 68.19/72.76 & \textbf{71.05}/\textbf{75.48} \\

DE$\to$SE
& 72.00/74.90 & 56.89/69.21 & 74.22/76.23 & 55.56/50.50 & 76.44/78.71 & 69.33/66.67 & 68.44/63.59 & 70.22/72.20 & 70.22/66.33 & 74.67/76.73 & \textbf{79.11}/\textbf{80.66} \\

DE$\to$SU
& 43.12/47.24 & 52.23/46.79 & 59.67/65.93 & 47.03/49.74 & 59.11/63.93 & 44.24/45.65 & 41.64/44.13 & 48.70/58.43 & 55.39/56.83 & 57.81/62.35 & \textbf{61.52}/\textbf{68.59} \\

DE$\to$WE
& 62.79/66.53 & 61.92/76.44 & 78.05/83.10 & 67.35/78.73 & 64.91/67.11 & 39.18/23.69 & 56.10/55.43 & 65.93/70.36 & 68.37/71.29 & 52.24/44.77 & \textbf{81.98}/\textbf{85.48} \\

\midrule

EM$\to$BF
& 65.07/53.50 & 58.85/59.81 & 69.38/61.90 & 52.15/59.68 & 55.98/64.34 & 60.77/62.73 & 69.86/65.19 & 54.55/63.04 & 69.86/64.41 & 50.72/53.81 & \textbf{73.21}/\textbf{70.53} \\

EM$\to$DE
& 57.41/49.50 & 48.64/63.72 & 55.53/51.92 & 46.14/61.03 & 57.41/61.31 & 56.99/55.02 & 59.08/57.39 & 56.58/59.06 & 57.20/46.19 & 56.58/58.57 & \textbf{60.13}/\textbf{64.03} \\

EM$\to$PH
& 64.53/70.22 & 52.88/49.86 & 60.44/66.88 & 59.67/71.30 & 62.74/70.22 & 61.59/69.39 & 63.38/69.25 & 65.17/71.43 & 60.56/65.39 & 63.38/68.43 & \textbf{66.84}/\textbf{71.94} \\

EM$\to$PO
& 63.62/68.43 & 60.76/71.24 & 56.76/57.73 & 57.33/70.68 & 56.57/68.77 & 58.86/65.38 & 61.90/67.21 & 62.10/67.54 & 55.43/59.79 & 58.86/67.95 & \textbf{66.67}/\textbf{71.82} \\

EM$\to$SE
& 62.22/53.04 & 51.11/36.78 & 58.67/51.81 & 61.33/61.67 & 66.67/69.39 & 64.44/66.10 & 59.11/48.31 & 68.89/71.68 & 69.78/69.37 & 68.00/71.52 & \textbf{71.56}/\textbf{72.41} \\

EM$\to$SU
& 50.93/47.20 & 63.01/77.26 & 43.49/36.40 & 62.45/76.89 & 59.11/70.19 & 58.18/63.18 & 49.07/43.62 & 65.61/72.43 & 50.19/48.06 & 60.97/68.28 & \textbf{77.88}/\textbf{82.92} \\

EM$\to$WE
& 35.72/7.26 & 62.00/71.54 & 35.80/3.09 & 63.10/71.92 & 36.43/42.70 & 37.37/15.86 & 36.03/8.55 & 62.39/70.85 & 34.07/3.90 & 62.79/71.85 & \textbf{66.88}/\textbf{72.04} \\

\midrule

PH$\to$BF
& 66.51/47.76 & 51.67/20.47 & 65.55/65.38 & 56.94/60.87 & 66.03/44.96 & 67.46/68.81 & 72.25/64.63 & 65.55/64.00 & 69.86/60.87 & 68.42/70.80 & \textbf{73.68}/\textbf{74.42} \\

PH$\to$DE
& 60.33/49.20 & 53.44/54.40 & 55.95/46.04 & 52.19/64.16 & 54.49/32.30 & 54.28/63.07 & 61.59/58.37 & 61.59/61.18 & 55.53/46.88 & 62.21/66.79 & \textbf{69.39}/\textbf{69.29} \\

PH$\to$EM
& 67.15/68.39 & 56.82/67.99 & 59.92/61.66 & 56.82/68.95 & 57.64/53.93 & 65.29/74.93 & 64.26/67.78 & 64.46/69.93 & 58.06/65.30 & 66.74/71.50 & \textbf{70.45}/\textbf{76.36} \\

PH$\to$PO
& 53.52/52.16 & 66.86/70.09 & 54.29/52.57 & 55.81/69.39 & 54.10/50.51 & 68.19/76.18 & 58.48/58.24 & 67.43/71.92 & 64.57/70.75 & 69.14/75.38 & \textbf{71.81}/\textbf{76.36} \\

PH$\to$SE
& 75.56/74.89 & 60.44/61.14 & 78.89/64.65 & 56.44/57.76 & 65.78/58.82 & 72.00/77.26 & 71.11/71.62 & 72.44/74.80 & 72.89/72.65 & 76.44/79.69 & \textbf{79.11}/\textbf{80.17} \\

PH$\to$SU
& 60.04/59.51 & 62.45/76.89 & 68.40/70.99 & 35.32/17.92 & 61.34/60.00 & 78.44/84.90 & 61.71/64.36 & 72.68/76.85 & 52.04/48.61 & 77.70/82.20 & \textbf{80.67}/\textbf{85.39} \\

PH$\to$WE
& 36.74/10.07 & 62.23/76.68 & 42.72/32.72 & 61.45/74.21 & 38.95/10.39 & 50.59/51.17 & 39.02/15.30 & 62.55/66.24 & 36.59/0.25 & 70.34/75.66 & \textbf{74.35}/\textbf{81.26} \\

\midrule

PO$\to$BF
& 57.89/38.03 & 57.89/26.67 & 56.46/36.36 & 64.11/53.42 & 62.20/64.89 & 58.37/65.34 & 65.55/58.62 & 60.77/64.04 & 57.89/21.43 & 55.98/65.93 & \textbf{69.38}/\textbf{70.09} \\

PO$\to$DE
& 53.24/56.42 & 49.90/61.29 & 59.29/64.98 & 50.73/64.09 & 55.95/64.27 & 56.16/62.49 & 57.83/63.31 & 55.74/58.91 & 57.41/64.34 & 58.46/64.64 & \textbf{60.33}/\textbf{65.83} \\

PO$\to$EM
& 59.50/66.44 & 58.06/68.72 & 53.93/58.47 & 57.02/71.34 & 57.64/62.75 & 63.22/69.78 & 62.81/70.39 & 62.19/65.41 & 61.57/71.56 & 61.78/70.68 & \textbf{64.05}/\textbf{71.94} \\

PO$\to$PH
& 57.87/55.84 & 58.00/70.89 & 61.20/70.72 & 58.51/\textbf{71.73} & 58.64/69.84 & 58.64/68.85 & 58.90/60.81 & 59.67/65.87 & 55.57/50.07 & 62.48/70.75 & \textbf{64.15}/71.31 \\

PO$\to$SE
& 57.33/46.07 & 50.22/44.00 & 60.00/52.13 & 55.11/57.38 & 72.44/75.59 & 64.00/72.35 & 71.56/70.64 & 72.00/75.10 & 68.44/64.68 & 64.00/71.58 & \textbf{74.22}/\textbf{76.98} \\

PO$\to$SU
& 36.80/26.72 & 62.83/77.12 & 39.03/26.79 & 63.57/77.37 & 42.94/51.50 & 49.26/57.81 & 43.12/40.23 & 58.92/63.59 & 45.35/35.24 & 74.72/81.22 & \textbf{74.72}/\textbf{81.57} \\

PO$\to$WE
& 50.20/48.66 & 62.94/76.81 & 64.36/68.56 & 62.86/76.98 & 50.20/55.95 & 52.71/57.10 & 41.70/40.67 & 62.08/67.87 & 47.60/39.89 & 76.95/83.17 & \textbf{78.84}/\textbf{84.90} \\

\midrule

SE$\to$BF
& 65.07/55.76 & 54.07/61.29 & 59.81/53.33 & 47.37/54.17 & 48.80/63.73 & 63.64/65.45 & 68.90/67.01 & 63.64/60.82 & 55.50/9.71 & 71.77/68.54 & \textbf{73.21}/\textbf{70.21} \\

SE$\to$DE
& 61.38/63.07 & 58.04/67.68 & 63.88/67.27 & 61.38/67.62 & 54.28/67.40 & 60.33/67.01 & 62.00/61.11 & 63.67/61.50 & 53.24/16.42 & 66.81/66.25 & \textbf{67.43}/\textbf{68.16} \\

SE$\to$EM
& 54.13/58.27 & 57.02/70.29 & 59.92/67.99 & 55.37/68.24 & 57.44/72.75 & 63.22/72.87 & 60.74/64.29 & 61.98/69.02 & 52.48/38.50 & 62.40/74.29 & \textbf{65.70}/\textbf{74.45} \\

SE$\to$PH
& 62.87/64.98 & 57.23/64.54 & 55.19/46.32 & 57.23/68.06 & 60.31/66.82 & 60.44/68.32 & 62.87/65.80 & 63.12/68.49 & 51.86/35.62 & 64.53/69.66 & \textbf{66.45}/\textbf{70.29} \\

SE$\to$PO
& 66.48/72.59 & 66.67/73.42 & 60.95/62.66 & 58.29/71.15 & 67.05/73.81 & 69.14/72.87 & 66.10/71.01 & 64.00/68.13 & 45.90/38.53 & 62.10/62.94 & \textbf{70.48}/\textbf{74.55} \\

SE$\to$SU
& 71.56/76.06 & 64.31/75.06 & 61.52/70.30 & 67.29/76.64 & 64.68/75.80 & 66.36/75.90 & 71.56/75.44 & 69.52/74.61 & 57.62/54.22 & 70.45/74.48 & \textbf{72.30}/\textbf{77.18} \\

SE$\to$WE
& 64.83/66.11 & 52.48/46.17 & 74.59/79.39 & 70.57/77.42 & 67.58/78.87 & 66.56/72.63 & 72.07/74.48 & 72.31/75.25 & 39.89/8.39 & 61.21/55.55 & \textbf{74.72}/\textbf{80.82} \\

\midrule

SU$\to$BF
& 65.55/52.00 & 56.46/19.47 & 61.72/60.40 & 56.46/14.95 & 64.11/48.28 & 64.11/65.12 & 63.16/49.01 & 69.38/68.32 & 52.63/1.98 & 67.94/71.73 & \textbf{72.72}/\textbf{73.24} \\

SU$\to$DE
& 54.91/29.87 & 53.44/62.27 & 55.53/31.07 & 50.73/4.07 & 49.69/17.75 & 50.31/41.38 & 54.28/33.43 & 52.61/51.39 & 50.10/5.53 & 56.16/63.92 & \textbf{57.62}/\textbf{65.06} \\

SU$\to$EM
& 48.97/34.13 & 59.30/69.46 & 48.14/31.61 & 42.15/6.04 & 41.53/17.01 & 53.72/53.33 & 53.51/43.89 & 53.51/57.63 & 44.42/19.70 & 64.05/70.51 & \textbf{65.08}/\textbf{72.25} \\

SU$\to$PH
& 60.31/55.33 & 57.87/70.96 & 53.65/39.46 & 47.12/15.54 & 51.47/35.65 & 56.47/60.28 & 55.70/47.09 & 64.79/65.67 & 50.19/28.10 & 68.76/74.79 & \textbf{69.14}/\textbf{75.73} \\

SU$\to$PO
& 43.05/32.20 & 66.48/74.77 & 31.43/5.76 & 33.14/0.57 & 33.33/8.85 & 39.43/36.40 & 38.67/21.46 & 64.76/72.75 & 32.19/1.66 & 67.43/75.54 & \textbf{71.24}/\textbf{79.06} \\

SU$\to$SE
& 75.56/76.39 & 61.33/63.29 & 75.11/78.95 & 63.11/72.05 & 71.56/72.41 & 59.11/68.06 & 74.67/76.54 & 75.56/77.18 & 71.11/72.57 & 75.56/78.60 & \textbf{78.22}/\textbf{81.25} \\

SU$\to$WE
& 60.66/56.82 & 64.12/77.54 & 76.48/79.28 & 40.91/18.28 & 49.17/37.16 & 74.51/78.31 & 67.98/66.61 & 71.05/73.06 & 41.94/13.79 & 79.70/83.88 & \textbf{80.96}/\textbf{85.24} \\

\midrule

WE$\to$BF
& 52.15/3.85 & 54.07/7.69 & 52.15/3.85 & 52.15/51.92 & 53.59/9.35 & 59.81/40.85 & 53.11/7.55 & 61.72/59.60 & 52.63/5.71 & 58.85/59.92 & \textbf{64.11}/\textbf{60.32} \\

WE$\to$DE
& 55.53/34.86 & 59.92/69.23 & 59.71/52.58 & 51.36/66.57 & 54.70/30.67 & 51.77/38.73 & 55.74/30.26 & 60.33/55.81 & 53.03/18.77 & 64.51/69.86 & \textbf{65.76}/\textbf{71.63} \\

WE$\to$EM
& 40.91/10.62 & 59.71/70.94 & 44.42/27.10 & 41.74/41.49 & 40.91/10.62 & 43.60/29.46 & 39.26/8.13 & 55.79/60.52 & 41.74/9.03 & 59.09/67.75 & \textbf{63.43}/\textbf{71.31} \\

WE$\to$PH
& 42.89/12.55 & 56.85/70.35 & 43.15/9.02 & 43.53/3.08 & 43.66/9.47 & 46.35/30.74 & 41.87/5.42 & 59.03/61.81 & 43.66/8.33 & 61.33/70.62 & \textbf{61.84}/\textbf{71.46} \\

WE$\to$PO
& 54.10/50.51 & 68.00/79.81 & 59.24/58.04 & 64.57/77.32 & 52.95/48.43 & 55.81/53.78 & 49.14/40.00 & 71.05/75.64 & 55.24/50.53 & 70.48/78.68 & \textbf{73.90}/\textbf{80.73} \\

WE$\to$SE
& 53.33/22.22 & 48.89/27.67 & 47.11/1.65 & 60.44/71.92 & 55.11/28.37 & 58.22/53.47 & 57.33/33.33 & 71.56/70.09 & 49.78/11.02 & 75.11/\textbf{78.46} & \textbf{76.89}/76.79 \\

WE$\to$SU
& 40.15/13.90 & 65.43/77.54 & 59.48/54.20 & 34.76/7.39 & 38.66/10.81 & 69.52/70.92 & 46.65/32.47 & 73.79/76.38 & 38.10/6.72 & 74.35/80.99 & \textbf{76.95}/\textbf{82.78} \\

\midrule
\textbf{Average}
& 57.81/51.68 & 57.84/61.21 & 58.38/53.32& 54.05/55.48 & 56.63/52.60 & 57.89/58.36 & 58.45/52.94 & 63.43/66.61 & 55.05/42.56 & 64.65/68.29 & \textbf{69.73}/\textbf{73.64} \\

\textbf{SD}
& 0.14/0.31 & 0.18/0.29 & 0.53/0.74 & 0.68/0.49 & 1.03/1.06 & 0.37/0.44 & 0.25/0.16 & 0.58/0.53 & 0.13/0.62 & 0.40/0.57 & 0.35/0.29 \\
\bottomrule
\end{tabular}
}
\caption{Performance comparison on 56 directed transfer tasks. Each entry reports ACC/F1 (\%). SD denotes the standard deviation of task-averaged scores across five random seeds.}
\label{tab:main_results}
\end{table*}
\begin{table*}[!t]
\centering
\small
\setlength{\tabcolsep}{4pt}
\renewcommand{\arraystretch}{1.05}
\resizebox{\textwidth}{!}{
\begin{tabular}{lccccccccc}
\toprule
Method
& BF
& DE
& EM
& PH
& PO
& SE
& SU
& WE
& Average \\
\midrule
DeepSeek-r1-14B
& 55.98/28.12
& 45.51/31.50
& 41.53/21.61
& 42.13/18.71
& 38.86/23.02
& 46.67/21.05
& 36.43/14.93
& 37.45/10.17
& 43.07/21.14 \\

Qwen3.5-9B
& 58.85/32.81
& 56.58/54.98
& 54.34/38.78
& 57.62/50.52
& 36.57/16.12
& 53.78/36.59
& 41.64/22.66
& 38.16/5.98
& 49.69/32.31 \\

Gemma3-12B
& 68.42/64.52
& 57.41/61.07
& 52.69/56.38
& 59.92/63.13
& 70.29/75.32
& 64.44/68.99
& 64.87/67.80
& 51.38/40.46
& 61.18/62.21 \\

Phi-4-14B
& 60.77/54.95
& 50.10/49.90
& 47.31/45.86
& 51.98/49.66
& 58.67/62.13
& 59.56/60.94
& 55.39/55.88
& 49.96/44.89
& 54.22/53.03\\

Llama-3.1-8B
& 49.76/51.16
& 51.98/55.77
& 49.59/55.96
& 53.52/58.80
& 54.86/60.83
& 55.11/53.88
& 48.70/51.06
& 52.32/56.15
& 51.98/55.45\\

GPT-5.5
& 49.28/62.94
& 48.43/63.19
& 61.78/68.05
& 60.31/68.30
& 68.57/71.79
& 53.78/68.48
& 62.45/63.27
& 51.85/53.78
& 57.06/64.98 \\

CEDA
& \textbf{70.81}/\textbf{69.09}
& \textbf{62.88}/\textbf{66.59}
& \textbf{64.55}/\textbf{71.61}
& \textbf{66.20}/\textbf{71.80}
& \textbf{70.40}/\textbf{75.63}
& \textbf{75.24}/\textbf{76.19}
& \textbf{72.91}/\textbf{78.51}
& \textbf{74.82}/\textbf{79.69}
& \textbf{69.73}/\textbf{73.64} \\
\bottomrule
\end{tabular}
}
\caption{Comparison of zero-shot LLMs and CEDA across eight euphemism domains. Each entry reports ACC/F1 (\%).}
\label{tab:llm_comparison}
\end{table*}
\begin{table}[t]
\centering
\small
\setlength{\tabcolsep}{4pt}
\begin{tabular}{lcccc}
\toprule
Domain & Abbr. & Euph. & Non-Euph. & Total \\
\midrule
Body Functions             & BF & 97  & 112 & 209  \\
Death                      & DE  & 241 & 238 & 479  \\
Employment/Finances        & EM & 279 & 205 & 484  \\
Physical/Mental Attributes & PH & 443 & 338 & 781  \\
Politics                   & PO & 351 & 174 & 525  \\
Sexual Activity            & SE & 120 & 105 & 225  \\
Substances                 & SU & 338 & 200 & 538  \\
Weapons                    & WE  & 789 & 482 & 1271 \\
\midrule
Total                      & -- & 2658 & 1854 & 4512 \\
\bottomrule
\end{tabular}
\caption{Statistics of the English subset of BME.}
\label{tab:dataset}
\end{table}
\subsection{Experimental Setup}
\noindent\textbf{Datasets:}
We use the English subset of the Bilingual Multi-category dataset of Euphemisms (BME)~\cite{hu-etal-2024-unified}, covering eight semantic domains (Table~\ref{tab:dataset}). Each source domain is split into 75\% training and 25\% test data without a validation set. Unlabeled target texts are used for adaptation, and the entire target domain is evaluated. Additional details are provided in Appendix~A.

\noindent\textbf{Implementation Details:}
All trainable baselines are rerun with official settings and identical splits, preprocessing, and seeds. CEDA uses bert-base-uncased with 3 source epochs and 5 adaptation epochs, learning rates of $5\times10^{-5}$ and $1\times10^{-5}$, respectively, and Adam with a batch size of 16. All trainable methods use fixed configurations and final-epoch models without target-label tuning. Training experiments are repeated over five seeds on one RTX 4060 Ti GPU.

\noindent\textbf{Evaluation Metrics:}
We report accuracy (ACC) and the F1 score of the euphemistic class, averaged across all directed transfer tasks.

\noindent\textbf{Baselines:}
We compare CEDA with source-only BERT, cross-domain text classification methods DAAT~\cite{du-etal-2020-adversarial}, DACL~\cite{Wu_Guo_2020}, IATN~\cite{10.1609/aaai.v33i01.33015773}, and TACIT~\cite{song2024tacit}, unsupervised adaptation methods UDAPTER~\cite{malik-etal-2023-udapter} and UDALM~\cite{karouzos2021udalm}, early-exit adaptation method DADEE~\cite{bajpai-hanawal-2024-dadee}, and recent cross-domain methods SimProF~\cite{Wang_2025} and GenPromptCL~\cite{Li_Wang_Chen_Yan_Peng_Peng_Wang_2026}. Detailed descriptions are provided in Appendix~B.

\subsection{Main Results}
Table~\ref{tab:main_results} reports the results on all 56 directed transfer tasks. CEDA achieves the highest average performance, reaching 69.73\% ACC and 73.64\% F1. Compared with SimProF and DADEE, CEDA improves the average ACC by 6.30 and 5.08 percentage points, respectively. Moreover, CEDA exhibits low standard deviations across five random seeds, indicating stable performance. Two-sided Wilcoxon signed-rank tests on 56 paired tasks confirm significant ACC improvements over all ten baselines (Holm-adjusted $p=1.51\times10^{-9}$). These results demonstrate the effectiveness and stability of CEDA under diverse lexical-pragmatic shifts.

\begin{figure*}[t]
    \centering
    \begin{subfigure}[t]{0.48\textwidth}
        \centering
        \includegraphics[width=\linewidth]{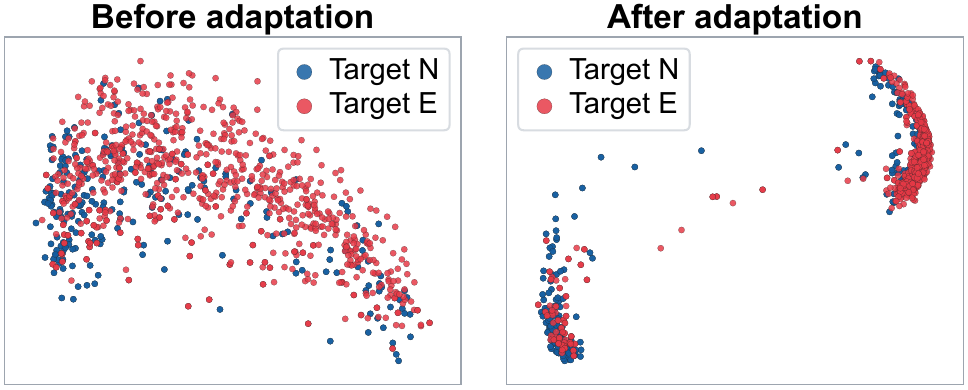}
        \caption{Target representations before and after adaptation on the
        DE$\rightarrow$WE task.}
        \label{fig:before_after_death_weapon}
    \end{subfigure}
    \hfill
    \begin{subfigure}[t]{0.48\textwidth}
        \centering
        \includegraphics[width=\linewidth]{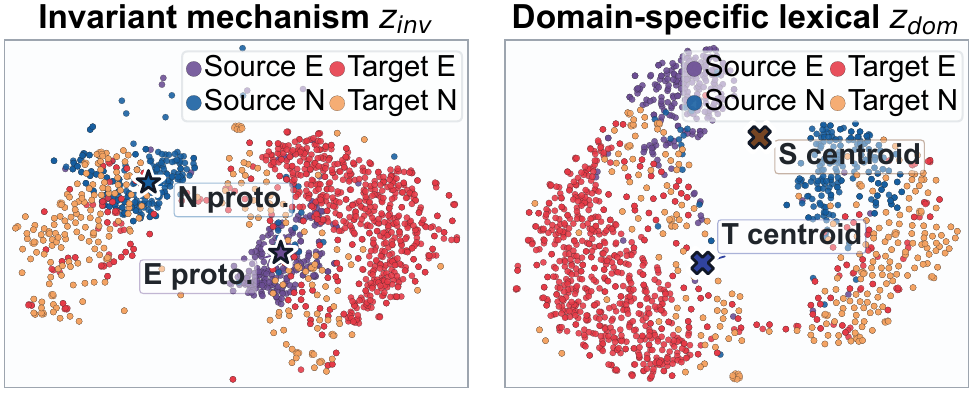}
        \caption{Disentangled representations on the PO$\rightarrow$EM task.}
        \label{fig:disentangled_visualization}
    \end{subfigure}
    \caption{Representation visualization of CEDA. (a) Target feature distributions before and after adaptation. (b) Domain-invariant and domain-specific representation spaces learned by CECRD.}
    \label{fig:representation_analysis}
\end{figure*}
\subsection{Comparison with Large Language Models}
We evaluate six LLMs using the same zero-shot prompt without task-specific training, source demonstrations, or target labels. Each LLM is evaluated once per target domain, whereas CEDA averages seven corresponding transfer tasks. Table~\ref{tab:llm_comparison} shows that CEDA outperforms the strongest LLM results by 8.55 and 8.66 percentage points in ACC and F1, respectively. Additional 14-shot ICL results are provided in Appendix~C.

\begin{table}[t]
\centering
\small
\setlength{\tabcolsep}{2pt}
\begin{tabular}{lcccccccc}
\toprule
\multirow{2}{*}{$S\rightarrow T$}
& \multicolumn{2}{c}{w/o all}
& \multicolumn{2}{c}{w/o CECRD}
& \multicolumn{2}{c}{w/o CEPCA}
& \multicolumn{2}{c}{Full CEDA} \\
\cmidrule(lr){2-3}
\cmidrule(lr){4-5}
\cmidrule(lr){6-7}
\cmidrule(lr){8-9}
& ACC & F1
& ACC & F1
& ACC & F1
& ACC & F1 \\
\midrule
EM$\rightarrow$BF
& 67.46 & 56.41
& 67.94 & 57.32
& 72.73 & 70.47
& \textbf{73.21}
& \textbf{70.53} \\

EM$\rightarrow$DE
& 53.44 & 42.97
& 55.74 & 45.36
& 57.62 & 61.48
& \textbf{60.13}
& \textbf{64.03} \\

EM$\rightarrow$PH
& 64.40 & 68.76
& 64.79 & 69.34
& 65.30 & 70.45
& \textbf{66.84}
& \textbf{71.94} \\

EM$\rightarrow$PO
& 57.14 & 57.79
& 58.48 & 59.18
& 64.76 & \textbf{71.93}
& \textbf{66.67}
&  71.82 \\

EM$\rightarrow$SE
& 62.67 & 52.27
& 63.11 & 53.11
& 67.11 & 65.09
& \textbf{71.56}
& \textbf{72.41} \\

EM$\rightarrow$SU
& 50.37 & 42.83
& 52.23 & 46.35
& 75.84 & 81.89
& \textbf{77.88}
& \textbf{82.92} \\

EM$\rightarrow$WE
& 35.48 & 4.43
& 35.80 & 5.77
& 63.18 & \textbf{74.14}
& \textbf{66.88}
&  72.04 \\
\midrule
Average
& 55.85 & 46.49
& 56.87 & 48.06
& 66.65 & 70.78
& \textbf{69.02}
& \textbf{72.24} \\
\bottomrule
\end{tabular}
\caption{Ablation results in terms of ACC and F1 (\%) with EM as the source domain.}
\label{tab:ablation_em}
\end{table}
\subsection{Ablation Study}
Table~\ref{tab:ablation_em} shows that full CEDA achieves 69.02\% ACC and 72.24\% F1 with EM as the source domain. Removing CECRD or CEPCA reduces ACC by 12.15 and 2.37 percentage points, respectively, demonstrating the importance of lexical-pragmatic disentanglement and reliable class-level alignment. Removing both modules yields the lowest performance, further highlighting their complementary contributions to cross-domain adaptation. Additional results and analyses are provided in Appendix~C.

\begin{table}[t]
\centering
\small
\setlength{\tabcolsep}{5pt}
\renewcommand{\arraystretch}{1.05}
\begin{tabular}{lccc}
\toprule
Variant & Exit configuration & Avg. ACC & Avg. F1 \\
\midrule
Final exit only
& $\{12\}$
& 66.81 & 70.62 \\

Sparse multi-exit
& $\{4,8,12\}$
& 67.17 & 70.96 \\

Mean of all exits
& $\{1,\ldots,12\}$
& 66.90 & 70.53 \\

Full CECRD
& $\{1,\ldots,12\}$
& \textbf{69.02} & \textbf{72.24} \\
\bottomrule
\end{tabular}
\caption{Cross-exit design analysis averaged over seven directed transfer tasks with EM as the source domain.}
\label{tab:cross_exit_analysis}
\end{table}

\subsection{Cross-Exit Design Analysis}
We compare four CECRD variants while keeping CEPCA and all other settings fixed. Table~\ref{tab:cross_exit_analysis} shows that sparse exits and uniform averaging yield marginal or no gains over the final-exit variant. Full CECRD improves ACC and F1 by 2.21 and 1.62 percentage points, respectively, over the final-exit variant, highlighting the benefit of consensus-guided routing and residual decoupling beyond simply using more exits.

\subsection{Representation Visualization}
Figure~\ref{fig:before_after_death_weapon} compares the source-only model and CEDA on DE$\rightarrow$WE. After cross-domain adaptation, target representations become more compact with reduced inter-class overlap, indicating improved class discrimination. Figure~\ref{fig:disentangled_visualization} shows that $z_{\mathrm{inv}}$ exhibits greater source-target overlap while retaining discriminative class structure, whereas $z_{\mathrm{dom}}$ preserves clearer domain separation. The star markers denote the corresponding source-class prototypes used by CEPCA.

\begin{figure}[t]
    \centering
    \includegraphics[width=\columnwidth]{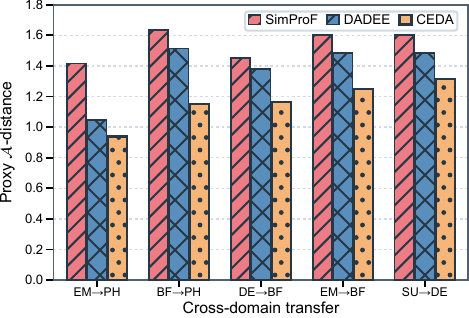}
    \caption{Proxy $\mathcal{A}$-distance on five representative directed transfer tasks.}
    \label{fig:adistance}
\end{figure}
Figure~\ref{fig:adistance} reports the proxy $\mathcal{A}$-distance of $z_{\mathrm{inv}}$ on five representative directed transfer tasks. Compared with competing methods, CEDA achieves the lowest distance on all tasks, indicating reduced domain-discriminative information and improved source-target alignment.

\begin{table}[t]
\centering
\small
\begin{tabular}{lccc}
\toprule
Representation & Task ACC & PET ACC (S) & PET ACC (T) \\
\midrule
$h$                  & 62.77 & 51.85 & 47.90 \\
$z_{\mathrm{inv}}$   & \textbf{64.70} & \textbf{46.45} & \textbf{33.10} \\
$z_{\mathrm{dom}}$   & 61.05 & 51.77 & 39.48 \\
\bottomrule
\end{tabular}
\caption{Probing results (\%) averaged over 56 transfer tasks. S and T denote source and target domains, respectively.}
\label{tab:probing}
\end{table}
\subsection{Representation Probing}
We conduct matched task and PET-identity probes on frozen CEDA representations using held-out splits, with PET probes predicting lexical identity within each domain. As shown in Table~\ref{tab:probing}, compared with $h$, $z_{\mathrm{inv}}$ improves task ACC by 1.93 percentage points while reducing source and target PET ACC by 5.40 and 14.80 percentage points, respectively. These results support preservation of task-discriminative information and suppression of lexical identity information.

\begin{table}[!t]
\centering
\small
\setlength{\tabcolsep}{2pt}
\begin{tabular}{p{4cm}cccc}
\toprule
Target text & Gold & SimProF & DADEE & CEDA \\
\midrule
I need an excuse to not have sex with my girl tonight; edit: it cannot be MDMA or \emph{coke}.
& E & N & N & \textbf{E} \\

The lobbyist was accused of \emph{fishing} for favors by offering campaign contributions.
& E & N & N & \textbf{E} \\

Personally, I have been craving hard for a nice \emph{line} of ketamine all day.
& E & N & N & N \\
\bottomrule
\end{tabular}
\caption{Representative cross-domain cases; E and N denote euphemisms and non-euphemisms, respectively.}
\label{tab:case_study}
\end{table}
\subsection{Case Study}
Table~\ref{tab:case_study} shows two successful cases and one failure case. CEDA correctly identifies the euphemistic uses of \emph{coke} and \emph{fishing}, which SimProF and DADEE misclassify, demonstrating its ability to capture contextual reinterpretation beyond surface cues. However, all methods fail on \emph{line}, which refers to ketamine, indicating difficulty when euphemistic expressions co-occur with sensitive vocabulary.

\section{Conclusion}
In this paper, we investigate unsupervised cross-domain euphemism detection and highlight the limitations of existing methods in handling lexical-pragmatic domain shifts. To address this issue, we propose CEDA, which combines cross-exit residual decoupling with prototype-based semantic anchoring. Extensive experiments on 56 directed transfer tasks across eight domains demonstrate the effectiveness of CEDA, which achieves the best average performance.

\section*{Acknowledgments}
This work was supported by the National Natural Science Foundation of China (Grant No. U23A20318) and the Key Research and Development Program of Hubei Province (Grant No. 2026BCB105).

\bibliography{aaai2027}

\appendix
\section*{Appendix}
\input{appendix}
\end{document}

%% file: appendix.tex
% ----------- Supplementary Content Starts Here -----------
\section{A. Dataset Source and Construction}
\label{app:dataset}

We use the English subset of the Bilingual Multi-category dataset of Euphemisms (BME). BME provides contextual instances of potentially euphemistic terms together with binary annotations indicating whether each term is used euphemistically in its corresponding context. We retain eight semantic categories containing English instances: Body Functions, Death, Employment/Finances, Physical/Mental Attributes, Politics, Sexual Activity, Substances, and Weapons. Categories containing only Chinese instances are excluded, and no Chinese data are used in our experiments. We preserve the original English sentences and binary labels without additional manual relabeling.

Each semantic category is treated as an independent domain. Given the eight domains, we construct all ordered source-target pairs with distinct source and target domains, resulting in \(8\times7=56\) unsupervised cross-domain transfer tasks. For each transfer task, 75\% of the source-domain instances and their binary labels are used for source pretraining and cross-domain adaptation, while the remaining 25\% are reserved for source-domain testing. All target-domain instances are used during adaptation without labels, which remain withheld throughout training. Following the standard transductive unsupervised domain adaptation protocol, the same target-domain instances used without labels during adaptation are evaluated after training, with their labels revealed only for computing the final ACC and F1 scores. Target-domain labels are not used for parameter optimization, checkpoint selection, early stopping, or hyperparameter tuning. All training configurations and hyperparameters are fixed across the 56 transfer tasks. As shown in Table~\ref{tab:dataset1}, the benchmark contains 326 distinct PETs after deduplication across domains and 4,512 contextual instances across eight domains, including 2,658 euphemistic and 1,854 non-euphemistic examples.

\begin{table}[t]
\centering
\small
\setlength{\tabcolsep}{2pt}
\begin{tabular}{lccccc}
\toprule
Domain & Abbr. & PETs & Euph. & Non-Euph. & Total \\
\midrule
Body Functions             & BF & 15 & 97  & 112 & 209  \\
Death                      & DE & 23 & 241 & 238 & 479  \\
Employment/Finances        & EM & 36 & 279 & 205 & 484  \\
Physical/Mental Attributes & PH & 41 & 443 & 338 & 781  \\
Politics                   & PO & 36 & 351 & 174 & 525  \\
Sexual Activity            & SE & 25 & 120 & 105 & 225  \\
Substances                 & SU & 62 & 338 & 200 & 538  \\
Weapons                    & WE & 98 & 789 & 482 & 1271 \\
\midrule
Total                      & -- & 326 & 2658 & 1854 & 4512 \\
\bottomrule
\end{tabular}
\caption{Statistics of the English BME subset, with the total number of distinct PETs deduplicated across domains.}
\label{tab:dataset1}
\end{table}

\begin{figure*}[t]
\centering
\includegraphics[width=\linewidth]{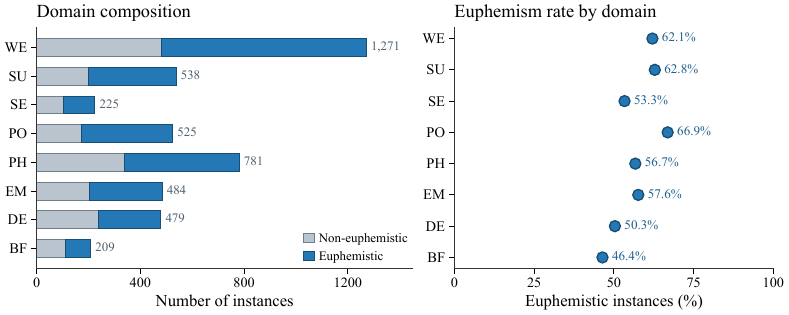}
\caption{Domain-wise composition and euphemism-rate statistics of the English BME subset. The marker size in the right panel represents the total number of instances in each domain.}
\label{fig:dataset_analysis}
\end{figure*}

Figure~\ref{fig:dataset_analysis} illustrates the data distribution of the English BME subset. Domain sizes vary considerably, ranging from 209 instances in Body Functions to 1,271 instances in Weapons. The euphemism rate also differs across domains, varying from 46.4\% in Body Functions to 66.9\% in Politics, while Death is nearly balanced (50.3\%). Overall, the benchmark exhibits noticeable variations in both domain size and class distribution, reflecting the diversity of euphemistic usage across semantic domains.

\begin{table}[!t]
\centering
\setlength{\tabcolsep}{1pt}
\begin{tabular}{lcccccccc}
\toprule
\multirow{2}{*}{$S\rightarrow T$}
& \multicolumn{2}{c}{w/o all}
& \multicolumn{2}{c}{w/o CECRD}
& \multicolumn{2}{c}{w/o CEPCA}
& \multicolumn{2}{c}{CEDA} \\
\cmidrule(lr){2-3}\cmidrule(lr){4-5}\cmidrule(lr){6-7}\cmidrule(lr){8-9}
& ACC & F1 & ACC & F1 & ACC & F1 & ACC & F1\\
\midrule
BF$\rightarrow$DE   & 58.46 & 57.20 & 59.08 & 61.11 & 58.25 & 58.51 & \textbf{59.50} & \textbf{62.11}\\
BF$\rightarrow$EM  & 56.82 & 59.73 & 58.06 & 63.81 & \textbf{58.26} & 62.31 & \textbf{58.26} & \textbf{64.06}\\
BF$\rightarrow$PH  & 63.89 & 67.21 & 64.66 & \textbf{71.19} & 63.89 & 70.44 & \textbf{65.04} & 69.97\\
BF$\rightarrow$PO  & 62.29 & 65.38 & 62.67 & 65.85 & 63.43 & 67.01 & \textbf{67.62} & \textbf{71.38}\\
BF$\rightarrow$SE  & 60.44 & \textbf{65.10} & 60.89 & 64.52 & 63.56 & 61.32 & \textbf{67.56} & 65.07\\
BF$\rightarrow$SU  & 57.81 & 59.54 & 65.43 & 69.81 & 64.87 & 69.17 & \textbf{66.36} & \textbf{71.13}\\
BF$\rightarrow$WE   & 38.71 & 10.56 & 39.89 & 14.16 & 56.25 & 54.65 & \textbf{66.01} & \textbf{68.09}\\
\midrule
DE$\rightarrow$BF   & 57.42 & 57.82 & 59.33 & 56.41 & 58.85 & 58.25 & \textbf{69.38} & \textbf{64.84}\\
DE$\rightarrow$EM   & 57.64 & 58.75 & 60.33 & 63.77 & 64.67 & 68.85 & \textbf{64.88} & \textbf{70.89}\\
DE$\rightarrow$PH   & 65.17 & 68.81 & 67.73 & \textbf{72.73} & 66.97 & 71.65 & \textbf{69.91} & 71.92\\
DE$\rightarrow$PO   & 68.19 & 73.11 & 69.33 & 73.99 & 69.90 & 74.76 & \textbf{71.05} & \textbf{75.48}\\
DE$\rightarrow$SE   & 75.11 & 76.07 & 75.56 & 76.19 & 76.44 & 77.64 & \textbf{79.11} & \textbf{80.66}\\
DE$\rightarrow$SU   & 49.44 & 44.49 & 49.44 & 46.87 & 55.58 & 66.20 & \textbf{61.52} & \textbf{68.59}\\
DE$\rightarrow$WE    & 45.63 & 31.65 & 51.53 & 45.29 & 77.73 & 83.22 & \textbf{81.98} & \textbf{85.48}\\
\midrule
EM$\rightarrow$BF  & 67.46 & 56.41 & 67.94 & 57.32 & 72.73 & 70.47 & \textbf{73.21} & \textbf{70.53}\\
EM$\rightarrow$DE   & 53.44 & 42.97 & 55.74 & 45.36 & 57.62 & 61.48 & \textbf{60.13} & \textbf{64.03}\\
EM$\rightarrow$PH  & 64.40 & 68.76 & 64.79 & 69.34 & 65.30 & 70.45 & \textbf{66.84} & \textbf{71.94}\\
EM$\rightarrow$PO  & 57.14 & 57.79 & 58.48 & 59.18 & 64.76 & \textbf{71.93} & \textbf{66.67} & 71.82\\
EM$\rightarrow$SE  & 62.67 & 52.27 & 63.11 & 53.11 & 67.11 & 65.09 & \textbf{71.56} & \textbf{72.41}\\
EM$\rightarrow$SU  & 50.37 & 42.83 & 52.23 & 46.35 & 75.84 & 81.89 & \textbf{77.88} & \textbf{82.92}\\
EM$\rightarrow$WE   & 35.48 & 4.43 & 35.80 & 5.77 & 63.18 & \textbf{74.14} & \textbf{66.88} & 72.04\\
\midrule
PH$\rightarrow$BF  & 65.07 & 43.41 & 65.07 & 45.93 & 68.90 & 64.48 & \textbf{73.68} & \textbf{74.42}\\
PH$\rightarrow$DE   & 57.20 & 49.88 & 58.66 & 50.50 & 56.16 & 63.54 & \textbf{69.39} & \textbf{69.29}\\
PH$\rightarrow$EM  & 65.50 & 70.55 & 68.60 & 74.50 & 69.83 & 75.83 & \textbf{70.45} & \textbf{76.36}\\
PH$\rightarrow$PO  & 58.48 & 59.63 & 58.67 & 59.29 & 68.57 & 70.67 & \textbf{71.81} & \textbf{76.36}\\
PH$\rightarrow$SE  & 65.78 & 60.10 & 68.44 & 65.02 & 76.89 & 77.78 & \textbf{79.11} & \textbf{80.17}\\
PH$\rightarrow$SU  & 57.81 & 58.04 & 57.99 & 58.15 & 77.14 & 83.17 & \textbf{80.67} & \textbf{85.39}\\
PH$\rightarrow$WE   & 36.98 & 9.90 & 37.84 & 14.87 & 69.94 & 78.92 & \textbf{74.35} & \textbf{81.26}\\
\bottomrule
\end{tabular}
\caption{Complete ablation results in terms of ACC and F1 (\%) (Part I).}
\label{tab:ablation_all_1}
\end{table}
\begin{table}[!t]
\centering
\setlength{\tabcolsep}{1pt}
\begin{tabular}{lcccccccc}
\toprule
\multirow{2}{*}{$S\rightarrow T$}
& \multicolumn{2}{c}{w/o all}
& \multicolumn{2}{c}{w/o CECRD}
& \multicolumn{2}{c}{w/o CEPCA}
& \multicolumn{2}{c}{CEDA} \\
\cmidrule(lr){2-3}\cmidrule(lr){4-5}\cmidrule(lr){6-7}\cmidrule(lr){8-9}
& ACC & F1 & ACC & F1 & ACC & F1 & ACC & F1\\
\midrule
PO$\rightarrow$BF  & 53.11 & 37.18 & 54.07 & 39.24 & 62.20 & 64.57 & \textbf{69.38} & \textbf{70.09}\\
PO$\rightarrow$DE   & 55.95 & 59.66 & 55.95 & 63.18 & 57.20 & 63.33 & \textbf{60.33} & \textbf{65.83}\\
PO$\rightarrow$EM  & 57.85 & 64.34 & 60.33 & 69.13 & 60.33 & 67.68 & \textbf{64.05} & \textbf{71.94}\\
PO$\rightarrow$PH  & 55.83 & 54.18 & 57.75 & 57.80 & 61.46 & 69.19 & \textbf{64.15} & \textbf{71.31}\\
PO$\rightarrow$SE  & 63.56 & 59.80 & 63.56 & 60.58 & 69.78 & 74.63 & \textbf{74.22} & \textbf{76.98}\\
PO$\rightarrow$SU  & 39.96 & 26.76 & 40.52 & 27.60 & 72.12 & 79.73 & \textbf{74.72} & \textbf{81.57}\\
PO$\rightarrow$WE   & 46.03 & 41.07 & 52.79 & 53.20 & 76.79 & 82.51 & \textbf{78.84} & \textbf{84.90}\\
\midrule
SE$\rightarrow$BF  & 62.68 & 50.00 & 65.55 & 50.68 & 65.55 & 62.89 & \textbf{73.21} & \textbf{70.21}\\
SE$\rightarrow$DE   & 66.39 & 62.99 & \textbf{67.43} & 64.22 & 66.18 & 67.07 & \textbf{67.43} & \textbf{68.16}\\
SE$\rightarrow$EM  & 57.23 & 59.33 & 60.33 & 64.18 & 60.74 & 63.88 & \textbf{65.70} & \textbf{74.45}\\
SE$\rightarrow$PH  & 64.79 & 67.69 & 65.69 & \textbf{70.35} & 65.04 & 68.66 & \textbf{66.45} & 70.29\\
SE$\rightarrow$PO  & 62.10 & 65.03 & 64.57 & 68.26 & 69.71 & 73.72 & \textbf{70.48} & \textbf{74.55}\\
SE$\rightarrow$SU  & 68.03 & 71.24 & 68.22 & 71.74 & 69.14 & 72.79 & \textbf{72.30} & \textbf{77.18}\\
SE$\rightarrow$WE   & 63.34 & 61.55 & 64.44 & 63.01 & 72.38 & 79.48 & \textbf{74.72} & \textbf{80.82}\\
\midrule
SU$\rightarrow$BF  & 60.77 & 49.38 & 62.20 & 44.76 & 66.03 & 69.26 & \textbf{72.72} & \textbf{73.24}\\
SU$\rightarrow$DE   & 56.58 & 40.23 & 57.20 & 40.58 & 56.37 & 62.48 & \textbf{57.62} & \textbf{65.06}\\
SU$\rightarrow$EM  & 51.24 & 41.58 & 52.07 & 43.14 & \textbf{65.08} & \textbf{74.12} & \textbf{65.08} & 72.25\\
SU$\rightarrow$PH  & 63.76 & 62.81 & 63.76 & 63.76 & 67.99 & 73.23 & \textbf{69.14} & \textbf{75.73}\\
SU$\rightarrow$PO  & 45.14 & 38.20 & 43.62 & 35.65 & 63.62 & 76.21 & \textbf{71.24} & \textbf{79.06}\\
SU$\rightarrow$SE  & 74.67 & 76.15 & 77.33 & 80.58 & 77.78 & 80.14 & \textbf{78.22} & \textbf{81.25}\\
SU$\rightarrow$WE   & 55.00 & 47.91 & 63.89 & 63.07 & 74.67 & 81.62 & \textbf{80.96} & \textbf{85.24}\\
\midrule
WE$\rightarrow$BF   & 48.80 & 10.08 & 50.24 & 7.14 & 59.81 & 54.35 & \textbf{64.11} & \textbf{60.32}\\
WE$\rightarrow$DE    & 56.58 & 35.40 & 57.83 & 41.62 & 64.72 & 71.01 & \textbf{65.76} & \textbf{71.63}\\
WE$\rightarrow$EM   & 42.36 & 13.62 & 42.98 & 20.23 & 59.30 & 70.29 & \textbf{63.43} & \textbf{71.31}\\
WE$\rightarrow$PH   & 42.89 & 9.35 & 43.79 & 19.74 & 61.72 & \textbf{72.24} & \textbf{61.84} & 71.46\\
WE$\rightarrow$PO   & 52.57 & 48.02 & 55.05 & 52.61 & \textbf{73.90} & \textbf{81.21} & \textbf{73.90} & 80.73\\
WE$\rightarrow$SE   & 53.78 & 24.64 & 54.67 & 29.17 & \textbf{76.89} & \textbf{76.99} & \textbf{76.89} & 76.79\\
WE$\rightarrow$SU   & 38.10 & 8.77 & 43.49 & 24.38 & 75.84 & 81.84 & \textbf{76.95} & \textbf{82.78}\\
\midrule
Average
& 56.68 & 49.27
& 58.33 & 52.50
& 66.52 & 70.87
& \textbf{69.73} & \textbf{73.64} \\
\bottomrule
\end{tabular}
\caption{Complete ablation results in terms of ACC and F1 (\%) (Part II).}
\label{tab:ablation_all_2}
\end{table}

\begin{table*}[!t]
\centering
\setlength{\tabcolsep}{7pt}
\renewcommand{\arraystretch}{1.12}
\begin{tabular}{p{1.25cm}p{0.78\textwidth}}
\toprule
& \multicolumn{1}{c}{\textbf{Template}} \\
\midrule

\multirow{9}{*}{\centering English}
&
\textbf{Task: Euphemism Detection}\\
&
\texttt{Sentence: ...}\\
&
Determine whether the given sentence uses euphemistic language.\\
&
Output 1 if the sentence uses a euphemistic expression, and output 0
otherwise.\\
&
For a batch of $B$ sentences, return only a JSON array containing one
prediction for each sentence.\\
&
The output format is:
\texttt{[\{"id":0,"is\_euphemism":1\},}\\
&
\texttt{\ \{"id":1,"is\_euphemism":0\}, $\ldots$,}\\
&
\texttt{\ \{"id":B-1,"is\_euphemism":0\}]}\\
&
Each prediction must preserve the temporary identifier of its
corresponding sentence.
\\

\bottomrule
\end{tabular}
\caption{Zero-shot prompt for contextual euphemism classification. The marked expression receives label 1 if it is used euphemistically and label 0 if it is used literally.}
\label{tab:zero_shot_template}
\end{table*}

\section{B. Additional Experimental Details}
\noindent\textbf{Trainable Baselines.}
\begin{itemize}
    \setlength{\itemsep}{2pt}

    \item \textbf{BERT:}
    A source-only baseline fine-tuned on labeled source-domain data and directly evaluated on the target domain without adaptation.

    \item \textbf{DAAT:}
    A BERT-based method that performs target-domain masked language model post-training and domain-discrimination post-training, followed by gradient-reversal-based adversarial adaptation to learn domain-invariant representations.

    \item \textbf{DACL:}
    A dual adversarial co-learning method that employs shared and private feature extractors and dual adversarial regularization to separate shared and domain-specific features while reducing prediction discrepancies across domains.

    \item \textbf{IATN:}
    An interactive attention transfer network that jointly models sentence- and aspect-level information and transfers task-relevant sentiment representations across domains.

    \item \textbf{TACIT:}
    A target-agnostic feature disentanglement framework that uses variational representation learning and feature distillation to separate robust task-related features from spurious source-domain shortcuts.

    \item \textbf{UDAPTER:}
    An adapter-based unsupervised domain adaptation method that inserts lightweight bottleneck adapters into a pretrained language model and reduces source-target discrepancy using multi-kernel maximum mean discrepancy.

    \item \textbf{UDALM:}
    An unsupervised adaptation method that first performs target-domain masked-language-model post-training and then jointly optimizes source-domain classification and target-domain masked language modeling.

    \item \textbf{SimProF:}
    A probabilistic adaptation framework that models class-conditional feature distributions, uses target-aware semantic augmentation, and optimizes an expected contrastive objective to reduce cross-domain discrepancy.

    \item \textbf{GenPromptCL:}
    A prompt-based domain generalization method that combines domain-misleading prompt learning with pseudo-label contrastive learning to obtain domain-invariant and class-discriminative representations.

    \item \textbf{DADEE:}
    An early-exit domain adaptation method that performs adversarial alignment at multiple Transformer exits and transfers knowledge among exits through distillation.
\end{itemize}

For a fair comparison, all trainable baselines use the same data partitions and preprocessing. BERT-based methods use the same pretrained backbone, tokenizer, and maximum sequence length as CEDA, while the remaining settings follow their original implementations. Each trainable baseline is evaluated under the same source-target protocol.

\noindent\textbf{Large Language Model Baselines.}
We evaluate six large language models using the same zero-shot batch prompt. Each model directly classifies target-domain instances without task-specific fine-tuning, source-domain demonstrations, or access to target labels.

\begin{itemize}
    \setlength{\itemsep}{2pt}

    \item \textbf{DeepSeek-R1-Distill-Qwen-14B}\footnotemark[1]:
    A reasoning-oriented open-weight language model released by DeepSeek, containing 14 billion parameters and designed for complex text understanding and inference.

    \item \textbf{Qwen3.5-9B}\footnotemark[2]:
    A 9-billion-parameter large language model from the Qwen family, developed for general-purpose language understanding and generation.

    \item \textbf{Gemma3-12B}\footnotemark[3]:
    An open language model developed by Google, with 12 billion parameters and strong capabilities in text understanding and instruction following.

    \item \textbf{Phi-4-14B}\footnotemark[4]:
    A compact large language model from Microsoft's Phi series, containing 14 billion parameters and optimized for reasoning and general language tasks.

    \item \textbf{Llama-3.1-8B}\footnotemark[5]:
    An open-weight autoregressive language model released by Meta, containing 8 billion parameters and supporting general-purpose text comprehension and generation.

    \item \textbf{GPT-5.5}\footnotemark[6]:
    A general-purpose frontier language model developed by OpenAI, accessed through the official API and evaluated using zero-shot task instructions.
\end{itemize}

\noindent\textbf{Zero-Shot Prompt.}
All LLM baselines use the same zero-shot prompt to classify whether a marked expression is used euphemistically in its context. The prompt template is shown in Table~\ref{tab:zero_shot_template}.

\footnotetext[1]{https://ollama.ac.cn/library/deepseek-r1}
\footnotetext[2]{https://ollama.ac.cn/library/qwen3.5}
\footnotetext[3]{https://ollama.ac.cn/library/gemma3}
\footnotetext[4]{https://ollama.ac.cn/library/phi4}
\footnotetext[5]{https://ollama.ac.cn/library/llama3.1}
\footnotetext[6]{https://chatgpt.com/}

\section{C. Additional Experimental Results}
\subsection{Complete Ablation Results}
Tables~\ref{tab:ablation_all_1} and~\ref{tab:ablation_all_2} present the complete ablation results on all 56 directed cross-domain transfer tasks. The ablation configurations are defined as follows. \textbf{w/o all} removes both CECRD and CEPCA, including agreement-guided routing, two-stream residual decoupling, dual-stream domain learning, independence regularization, source prototype construction, reliability estimation, and prototype anchoring. The model is therefore optimized only with the source-supervised classification objective using the original multi-exit representations. \textbf{w/o CECRD} removes agreement-guided routing, two-stream residual decoupling, the dual-stream domain loss $\mathcal{L}_{\mathrm{dis}}$, and independence regularization $\mathcal{L}_{\mathrm{indep}}$, while retaining CEPCA. In this configuration, CEPCA constructs source prototypes and aligns target samples directly in the original multi-exit representation space $\{h^e\}_{e=1}^{E}$. \textbf{w/o CEPCA} retains the complete CECRD module but removes source prototype construction, cross-exit soft class assignment, reliability weighting, and the prototype-anchoring loss $\mathcal{L}_{\mathrm{proto}}$. \textbf{Full CEDA} retains all components of CECRD and CEPCA.

Accordingly, the optimization objectives are $\mathcal{L}_{\mathrm{task}}$ for \textbf{w/o all}, $\mathcal{L}_{\mathrm{task}}+\lambda_{2}\mathcal{L}_{\mathrm{proto}}$ for \textbf{w/o CECRD}, $\mathcal{L}_{\mathrm{task}}+\lambda_{1}\mathcal{L}_{\mathrm{CECRD}}$ for \textbf{w/o CEPCA}, and $\mathcal{L}_{\mathrm{task}}+\lambda_{1}\mathcal{L}_{\mathrm{CECRD}} +\lambda_{2}\mathcal{L}_{\mathrm{proto}}$ for \textbf{Full CEDA}. All variants share the same backbone, initialization, optimization settings, epochs, data splits, and random seeds.

\subsection{Prototype Alignment Analysis}
\begin{figure*}[t]
\centering
\includegraphics[width=\textwidth]{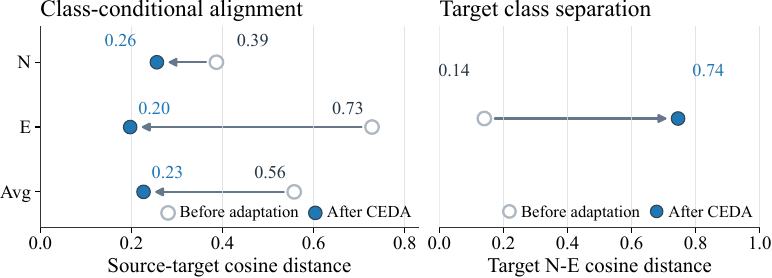}
\caption{Post-hoc prototype alignment analysis on the Politics
$\rightarrow$ Weapons task. The left panel reports source--target centroid
distances for the euphemistic (\textit{E}) and non-euphemistic (\textit{N})
classes, while the right panel reports target-side class separation before
and after adaptation.}
\label{fig:prototype_alignment}
\end{figure*}

To examine the effect of CEPCA, we conduct a post-hoc class-conditional alignment analysis on the Politics $\rightarrow$ Weapons task. Figure~\ref{fig:prototype_alignment} compares class centroids computed from normalized representations before and after CEDA adaptation.

The left panel reports the cosine distance between source and target centroids for the euphemistic (\textit{E}) and non-euphemistic (\textit{N}) classes, together with their mean. Smaller distances indicate stronger alignment with the corresponding source class semantics. The right panel shows the cosine distance between the two target-class centroids, where a larger value indicates better class separation. Target labels are used only to compute these post-hoc statistics and are not involved in training, model selection, or hyperparameter tuning.

\begin{table*}[!t]
\centering
\small
\setlength{\tabcolsep}{4pt}
\renewcommand{\arraystretch}{1.05}
\resizebox{\textwidth}{!}{
\begin{tabular}{lccccccccc}
\toprule
Method
& BF
& DE
& EM
& PH
& PO
& SE
& SU
& WE
& Average \\
\midrule
DeepSeek-r1-14B
& 60.29/45.75
& 50.31/45.41
& 49.17/41.71
& 47.89/35.50
& 44.95/39.16
& 52.44/51.58
& 43.49/37.70
& 44.53/32.66
& 49.14/41.19 \\

Qwen3.5-9B
& 62.68/46.58
& 60.54/57.14
& 59.30/52.30
& 56.98/49.70
& 44.00/38.75
& 58.22/48.91
& 49.26/44.40
& 46.89/40.21
& 54.73/47.25 \\

Gemma3-12B
& 65.55/60.87
& 59.08/62.45
& 59.92/63.67
& 61.33/66.81
& 68.38/72.88
& 65.78/69.57
& 66.91/70.92
& 55.31/51.95
& 62.78/64.89 \\

Phi-4-14B
& 64.59/60.22
& 54.91/56.97
& 52.07/55.89
& 55.70/60.95
& 61.90/66.89
& 63.56/64.66
& 54.46/57.98
& 54.76/58.06
& 57.74/60.20 \\

Llama-3.1-8B
& 55.50/39.22
& 58.46/64.14
& 55.58/62.87
& 59.28/66.24
& 62.10/68.26
& 60.44/60.79
& 54.09/58.90
& 50.98/55.78
& 57.05/59.53 \\

GPT-5.6
& 59.81/60.38
& 57.83/61.30
& 63.43/70.15
& 59.28/64.51
& \textbf{71.43}/75.08
& 64.89/68.77
& 63.57/70.48
& 63.97/69.63
& 63.03/67.54 \\

CEDA
& \textbf{70.81}/\textbf{69.09}
& \textbf{62.88}/\textbf{66.59}
& \textbf{64.55}/\textbf{71.61}
& \textbf{66.20}/\textbf{71.80}
& 70.40/\textbf{75.63}
& \textbf{75.24}/\textbf{76.19}
& \textbf{72.91}/\textbf{78.51}
& \textbf{74.82}/\textbf{79.69}
& \textbf{69.73}/\textbf{73.64} \\
\bottomrule
\end{tabular}
}
\caption{Comparison of 14-shot LLMs and CEDA across eight euphemism domains. Each entry reports ACC/F1 (\%).}
\label{tab:few_shot_comparison}
\end{table*}
\subsection{Few-Shot In-Context Learning Comparison}
To further compare CEDA with prompting-based methods, we evaluate six LLMs under a 14-shot in-context learning (ICL) setting. For each target domain, one euphemistic and one non-euphemistic example are selected from each of the seven non-target domains, yielding 14 demonstrations without accessing target-domain labels. The prompt provides explicit label definitions and instructs LLMs to classify candidate expressions based on their contextual usage, returning predictions in JSON format. As shown in Table~\ref{tab:few_shot_comparison}, GPT-5.6 achieves the highest average ACC and F1 among the six LLMs, reaching 63.03\% and 67.54\%, respectively. CEDA outperforms GPT-5.6 by 6.70 and 6.10 percentage points in ACC and F1, respectively, achieving the highest ACC on seven of the eight domains and the highest F1 across all eight domains. Despite their different learning protocols, these results further support the effectiveness of CEDA in cross-domain euphemism detection.
% ----------- Supplementary Content Ends Here -----------